\documentclass[conference]{IEEEtran}
\IEEEoverridecommandlockouts
\usepackage{cite}
\usepackage{amsmath,amssymb,amsfonts}
\usepackage{graphicx}
\usepackage{textcomp}
\usepackage{xcolor}
\usepackage{array}
\usepackage{stfloats}

\begin{document}

\title{Explainable Bangla Fake News Detection: A Comparative Study of BERT and Traditional Machine Learning Models}

\author{%
\fontsize{10}{12}\selectfont
\begin{minipage}[t]{0.32\textwidth}\centering
Ramisa Anan\\
\textit{Computer Science and Engineering}\\
\textit{BRAC University}\\
Dhaka, Bangladesh\\
ramisa.anan@g.bracu.ac.bd
\end{minipage}%
\begin{minipage}[t]{0.32\textwidth}\centering
Elizabeth Antora Modhu\\
\textit{Computer Science and Engineering}\\
\textit{BRAC University}\\
Dhaka, Bangladesh\\
elizabeth.antora.modhu@g.bracu.ac.bd
\end{minipage}%
\begin{minipage}[t]{0.32\textwidth}\centering
Arjun Suter\\
\textit{Computer Science and Engineering}\\
\textit{BRAC University}\\
Dhaka, Bangladesh\\
arjun.suter@g.bracu.ac.bd
\end{minipage}\\[1.2em]
\begin{minipage}[t]{0.32\textwidth}\centering
Ifrit Jamal Sneha\\
\textit{Computer Science and Engineering}\\
\textit{BRAC University}\\
Dhaka, Bangladesh\\
ifrit.jamal.sneha@g.bracu.ac.bd
\end{minipage}\hspace{0.08\textwidth}%
\begin{minipage}[t]{0.32\textwidth}\centering
Annajiat Alim Rasel\\
\textit{Computer Science and Engineering}\\
\textit{BRAC University}\\
Dhaka, Bangladesh\\
annajiat@bracu.ac.bd
\end{minipage}
}

\maketitle

\begin{abstract}
Fake news is a type of content that is inaccurate or misleading and it is usually published with the intention of damaging a person or organization's reputation. It has recently grown significantly in the online forum and on social media platforms like Facebook, Reddit, Twitter etc. Because of its falsified statements, people are often persuaded by false news, which has serious consequences in the real world. As a result, there is a growing interest in the field of fake news identification. Even though the majority of fake news identification studies are for English language, just few of them are for Bangla language. In our study, we propose a BERT-based system that uses stratified K-fold cross validation that can achieve 98.45\% test accuracy, whereas only the Random Forest can achieve 86.83\% accuracy among all the traditional machine learning models. Furthermore, we used Local Interpretable Model-Agnostic Explanations to provide explainability to our system. In this research, we have used the existing BanFakeNews dataset to identify Bangla Fake News. The primary focus of this paper is to develop a model that can recognize fake news in Natural Language Processing so that the developed model can decrease the time it takes to extract fake news from social media.
\end{abstract}


\section{Introduction}
Fake news is one kind of information that has been purposefully fabricated to misinform or manipulate the readers. Fake news contain stories which are written with the intention to mislead people and promoting a specific agenda's skewed point of view. Detecting fake news is the process of identifying news that is intentionally spread through news media or online social media platforms. The information we consume influences our ability to make decisions, and the information we consume influences our worldview \cite{b1}. This is why fake news can be a major threat. Online news portals have made our lives easier as we can get access to the daily news from anywhere we want. Despite the advantages, the biggest flaw of online news portals is fake news. Fake news is created for commercial or other reasons in order to make money or manipulate people's minds to make them believe a specific viewpoint \cite{b2}. Fake news on social media, can spread like wildfire in a matter of hours, has the potential to devastate our society as well as the whole country \cite{b3}. A study also shows that people tend to share the falsified news more than the authentic ones and this is another major downside of spreading fake news \cite{b4}.

Although there are many advanced models for detecting fake news, those models mostly emphasize on English or other languages. In Bangla language, there aren't many models that can reliably detect fake news. Therefore, our primary goal for this study is to develop an effective model which can recognize fake news in Bangla language. We used traditional machine learning algorithms, BERT with Stratified K-Fold to create comparison of detecting fake news.

The key goals of our study are as follows: (i) Develop an automated fake news detection system in Bangla that can be used in various NLP-based systems such as text-based news classifiers. (ii) Improve the overall efficiency of the process by doing research to determine the best framework. As the most prior researches for detecting false news have been conducted in English, we sought to focus on Bangla language.

The contribution of this article are as follows:
\begin{itemize}
\item A comprehensive study of several machine learning models for detecting fake news using the BanFakeNews dataset.
\item BERT with stratified K-fold cross validation model has been developed with the purpose of detecting fake news.
\item To investigate the interpretability of the proposed model, Local Interpretable Model-Agnostic Explanations is being used.
\end{itemize}
In this paper, section- II discusses related work in the domains of fake news detection. Data Description, Data Preprocessing, System Model and Model Specification are included in section- III. Section- IV discusses the performance evaluation. Finally, section- V concludes with a hope for enhanced model performance and future work in the same field.

\section{Related Works}
Initially, researchers believed that bots may be accountable for spreading misleading content faster, so they utilized advanced bot-identification technology to eliminate web-based entertainment shares produced by bots. Whereas, the result seemed to be quite the same, False news spread generally as fast as before. Which implied that individuals were answerable for the share-ability of misleading news. There have been very few drives taken to accomplish fake news recognition. Recognizing the effect of false news, specialists are attempting various procedures to track down a fast and programmed answer for identifying counterfeit news in the recent few years.

M. G. Hussain et al. in their paper tries to analyze Bangla fake news. As of the shortage of data, they stripped articles from renowned news portals such as- Prothom alo, Kaler kantho etc and collected almost 2500 news article datasets. In their paper, they used Support Vector Machine and Multinomial Naive Bayes classification models sequentially and observed that Support Vector Machine achieved a 96.64\% accuracy rate which is better than Multinomial Naive Bayes model with the accuracy of 93.32\% \cite{b5}.

A. A. Imran et al. applied a study on both the real and fake Bangla news available on the online news portals. Among seven significant Machine Learning algorithms, Deep Neural Network performed the best with 90\% accuracy \cite{b6}.

Identifying fake news from English tweets is a functioning active area of research. Also, a number of researches have already been done in this field. However, from the linguistic perspective, the ratio of detecting fake news in the Bangla Language is much lower than expected. Verifying fake news in Bangla is quite a tough task because of the less availability of the dataset. To identify phony news M. Z. Hossain et al. created a standard system written in Bangla particularly. Also, they brought an in-depth survey of the result they got with human performance regarding the detection of misinformation. For their research, they gathered 50,000 news in their dataset. They have achieved best results while incorporating all linguistic features with Support Vector Machine with a f1 score of 0.91 \cite{b7}.

In the study of bangla fake news detection, E. Hossain et al. used 57000 Bangla news dataset and applied K-fold cross-validation on Bi-LSTM with the Glove along with FastText model searching for Bangla fake news. This study got 95\% and 94\% accuracy rates concurrently through training, they also used GRU in their study which shows 77\% accuracy \cite{b8}.

On the other hand, T. Islam et al. observed Facebook and YouTube comment for scam filtering with text documents within the fake Bangla context. They collect 1965 public data by extracting comments on Facebook and YouTube for the experiment. By applying Multinomial Na\"{\i}ve Bayes (MNB) they got an accuracy of 82.44\% \cite{b9}.

In another research M. Z. H. George et al. used a dataset containing around 50,000 Bangla news and proposed a hybrid model of Convolutional Neural Network along with LSTM architecture for Bangla fake news or data identification. The model obtains 75.05\% accuracy by initializing its work by collecting data through websites while using a deep learning methodology \cite{b10}.

\begin{table}[htbp]
\caption{Table Type Styles}
\label{tab:related}
\begin{center}
\begin{tabular}{|p{1.9cm}|p{2.2cm}|p{1.2cm}|p{1.2cm}|}
\hline
\textbf{\textit{Model}} & \textbf{\textit{Datasets}} & \textbf{\textit{Accuracy}} & \textbf{\textit{Reference}} \\
\hline
Support Vector Machine & Bangla News Articles & 96.64\% & \cite{b5} \\
\hline
Deep Neural Network & Online News Portals & 90\% & \cite{b6} \\
\hline
All linguistics features with Support Vector Machine & News Articles & 91\% & \cite{b7} \\
\hline
Bidirectional-LSTM & Bangla News Articles & 95\% & \cite{b8} \\
\hline
Multinomial Naive Bayes & Public Comments from Facebook and Youtube & 82.44\% & \cite{b9} \\
\hline
Hybrid Convolutional Neural Network + LSTM & Bangla News & 75.05\% & \cite{b10} \\
\hline
\end{tabular}
\end{center}
\end{table}

\section{System Model}
This section provides an overview of our suggested fake news detection model. There are two sub-subsections inside sub-section \ref{sec:data}, where we have described our data description in the first sub-section, and data preprocessing is covered in the second. Our suggested model is covered in detail in sub-section \ref{sec:sysmodel} of this study. Finally, \ref{sec:modelspec} reveals the model specification of our paper.

\subsection{Data}\label{sec:data}
\subsubsection{Data Description}
In this study, we used the BanFakeNews Dataset in our implementation models. We utilized the LabeledAuthentic-7K and LabeledFake-1K files from the dataset. Afterwards, we merged the two datasets, then analyzed and processed them before applying them to our suggested model. The dataset contains 8501 data points, with around 7000 categorized as authentic news and 1000 identified as fake news. Even though our dataset is not perfectly balanced, we may conclude that its quality is moderate. The dataset has been classified as `0' and `1', where `0' representing fake news and `1' representing authentic news. We used the news headline of the dataset to detect false news, since news headlines convey more about news authenticity. To acquire a comprehensive picture of the data, we thoroughly analyzed the length of news headlines \cite{b7}.

\subsubsection{Data Preprocessing}
Data preprocessing is a crucial stage before training any model on a dataset. Firstly, we removed unnecessary punctuation and tags. We eliminated those because they would not provide any useful information. Stop words, which are generally very common words, are the words that are typically filtered away prior to processing a natural language dataset. In order to focus more on the vital information, we eliminated the low-level information from our data by deleting these words. There are very few tokens involved in training, that is why the removal of stop words reduces the size of the dataset as well as the training time. Tokenization splits up text into a collection of meaningful parts, or tokens. After the tokenization process, we acquired character strings that are free of spaces and are considered to be tokens. We have cleaned the dataset using these data processing methods.

\subsection{System Model}\label{sec:sysmodel}
\begin{figure*}[t]
\centering
\includegraphics[width=0.78\textwidth]{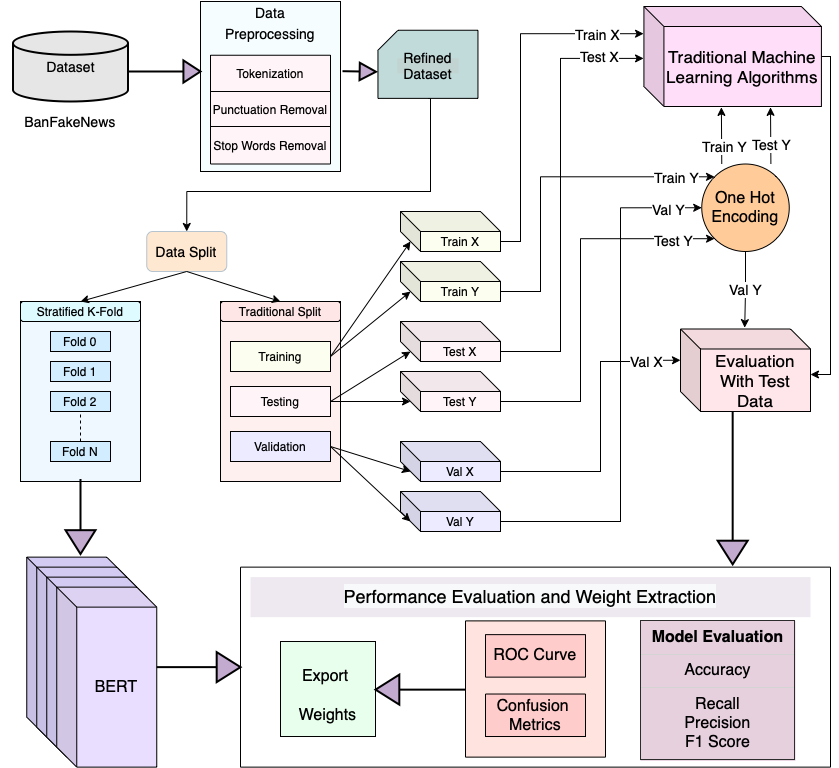}
\caption{Proposed System Model: Interpretable Bangla Fake News Classification}
\label{fig:system}
\end{figure*}

Initially, we chose to use the BanFakeNews dataset to examine our model. While working with text in Natural Language Processing, text cleaning is a very essential step. As it is an existing dataset, we had to consider a range of preprocessing procedures to clean the data because the obtained data can be often noisy. Next, we have divided the data into two portions to use the traditional split and stratified K-Fold, where the stratified K-Fold is employed with BERT in order to feed the data to our preferred model. Moreover, we have the typical split of three parts: training, testing, and validation, where the training set includes 60\% of the data, while the test and validation sets each include 20\%. On the labels for each of the three split sets, we then ran one hot encoding. The train and test sets were later fed into machine learning models, including Random Forest, Logistic Regression, Decision Tree, K-Nearest Neighbor, Stochastic Gradient Descent, Support Vector Machine, Multinomial Naive Bayes as well as stratified K-Fold as Cross-Validation with BERT. We assessed the efficiency of our trained model using the validation set after training the model. Alongside the ROC curve and confusion metrics, we have also used a variety of performance measures in order to determine which model tends to be more efficient in terms of accuracy, Recall, precision, F1 scores. We have undertaken a thorough comparison between the trained models with one another. We evaluated the model and those assessed using a test dataset to discover whichever model works better in detecting bogus news. Lastly, we export the best suited model based on our analysis. We applied LIME with the exported model, which helped in adding explainability to our analysis. Importantly, it is an approach for approximating any black box machine learning model and explaining each individual prediction using a local, interpretable model. This helps us understand how our model analyzes and categorizes a prediction owing to its explainability. Figure \ref{fig:system} shows the workflow diagram of our proposed model.

\begin{table*}[b]
\caption{Performance Evaluation: Traditional Machine Learning Models}
\label{tab:ml}
\begin{center}
\begin{tabular}{|l|c|c|c|c|}
\hline
\textbf{\textit{Model}} & \textbf{\textit{Accuracy}} & \textbf{\textit{Precision}} & \textbf{\textit{Recall}} & \textbf{\textit{F-1 Score}} \\
\hline
Random Forest & 86.83 & 86.48 & 100.00 & 92.75 \\
\hline
Support-Vector Machines & 85.95 & 85.71 & 100.00 & 92.30 \\
\hline
Logistic Regression & 84.24 & 84.24 & 100.00 & 91.45 \\
\hline
K-Nearest Neighbor & 82.25 & 84.97 & 95.88 & 90.10 \\
\hline
Decision Tree & 78.78 & 87.96 & 86.67 & 87.31 \\
\hline
Stochastic Gradient Descent & 63.20 & 84.75 & 68.67 & 75.87 \\
\hline
Multinomial Naive Bayes & 55.50 & 85.65 & 56.66 & 68.21 \\
\hline
\end{tabular}
\end{center}
\end{table*}

\begin{table*}[t]
\caption{Performance Evaluation: BERT Using Stratified K-Fold Cross Validation}
\label{tab:bert}
\begin{center}
\begin{tabular}{|c|c|c|c|c|c|c|c|}
\hline
\textbf{Fold N} & \textbf{Precision} & \textbf{Recall} & \textbf{F-1 Score} & \textbf{Validation} & \textbf{Validation} & \textbf{Validation} & \textbf{Validation} \\
 & & & & \textbf{Accuracy} & \textbf{Precision} & \textbf{Recall} & \textbf{F-1 Score} \\
\hline
0 & 89.83 & 85.52 & 87.48 & 92.80 & 88.31 & 82.38 & 84.96 \\
\hline
1 & 96.78 & 87.79 & 91.58 & 93.93 & 91.72 & 83.63 & 87.02 \\
\hline
2 & 98.21 & 98.33 & 98.27 & 95.86 & 91.92 & 92.13 & 92.02 \\
\hline
3 & 99.82 & 99.57 & 99.69 & 98.45 & 97.40 & 96.56 & 96.97 \\
\hline
\end{tabular}
\end{center}
\end{table*}

\subsection{Model Specification}\label{sec:modelspec}
We implemented some traditional machine learning approaches: Random Forest, Decision Tree, K-Nearest Neighbor, Multinomial Na\"{\i}ve Bayes, Logistic Regression, Stochastic Gradient Descent and Support-Vector Machine. These machine learning approaches help to detect the fake news. The classifiers are trained with training dataset and these classifiers can automatically detect fake news. In our proposed model, we also have used BERT with stratified K-fold cross validation. It is a deep learning model that is based on transformers. Each output unit of a transformer is attached to each input unit, and their correlation is automatically calculated based on their connection \cite{b11}. Whereas, K-fold is a cross-validation technique used to measure a machine learning model's ability on untested data. Additionally, we employed LIME, which improves our system's interpretability. LIME offers a broad framework and clarifies the reasoning behind predictions or recommendations given by AI \cite{b12}.

\section{Performance Evaluation}
In this section, we discussed the performance evaluation of our models using the dataset. For our models, we have used the dataset to evaluate the traditional machine learning models and also to implement BERT with Stratified K-fold. We have also implemented Local Interpretable Model-Agnostic Explanations (LIME), which helps us understand how our model comprehends and classifies a prediction.

\subsection{Traditional Machine Learning Models}
\begin{figure}[htbp]
\centering
\includegraphics[width=0.95\columnwidth]{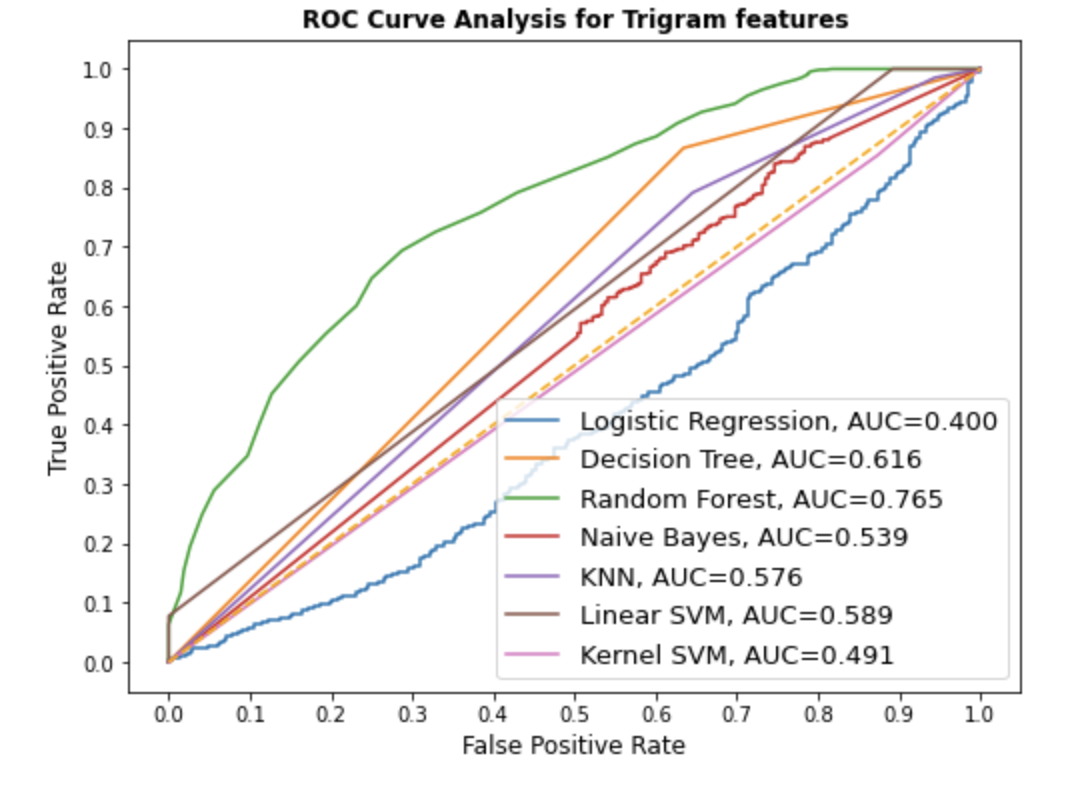}
\caption{ROC Curve of Traditional Machine Learning Models}
\label{fig:roc}
\end{figure}

After applying the dataset to the seven traditional machine learning models, we were able to evaluate accuracy, precision, recall, and f1-score. Table \ref{tab:ml} displays a comparison of traditional machine learning models. As can be observed from all the models mentioned, the Random Forest model that we ran on the dataset gave us 86.83\% accuracy, 86.48\% precision, 100\% recall, and 92.75\% f1-score. Then, using Radial Basis Function kernel Support Vector Machine, we were able to achieve 85.71\% precision, 100\% recall with a f1-score of 92.30\%. The precision for the Logistic Regression model is 84.24\%, and we also receive a recall of 100\% and a f1-score of 91.45\%. Next, the K-Nearest Neighbor provides accuracy of 84.97\%, recall of 95.88\%, and f1 score of 90.10\%. We deployed the Decision Tree and obtained a recall of 86.67\%, a f1-score of 87.31\%, precision of 87.96\%. Afterwards, the Stochastic Gradient Descent gave us 84.75\% precision, 68.67\% recall, and a 75.87\% f1-score. Lastly, we used the Multinomial Naive Bayes, which provided us with 85.65\% precision and 56.66\% recall with f1-score values of 68.21\%. A binary classification problem assessment measure is the ROC curve. This probability curve successfully separates the real components by plotting true positives vs false positives at various threshold values. Figure \ref{fig:roc} shows the ROC curve of the traditional machine learning models, where Random Forest has the highest AUC value of 0.765. Through analyzing both table \ref{tab:ml} and figure \ref{fig:roc}, we can conclude that the Random Forest outperforms the other traditional machine learning models and attain a satisfactory level of accuracy in identifying fake news.

\subsection{BERT with K-Fold Cross Validation}
\begin{figure}[htbp]
\centering
\includegraphics[width=0.95\columnwidth]{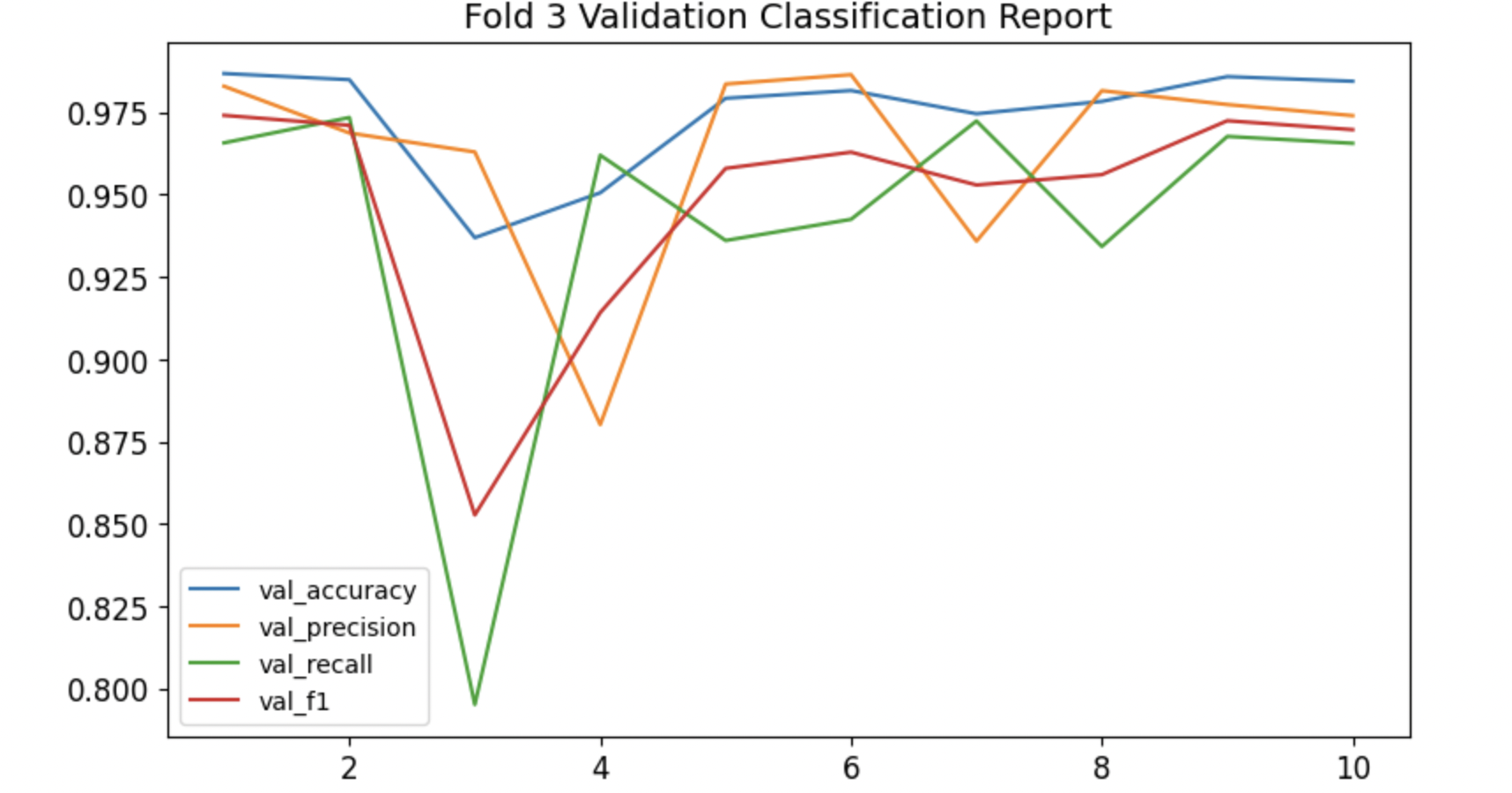}
\caption{BERT using Stratified K-Fold 3: The curve of validation Accuracy,Precision, Recall and F-1 Score}
\label{fig:fold3metrics}
\end{figure}

\begin{figure}[htbp]
\centering
\includegraphics[width=0.95\columnwidth]{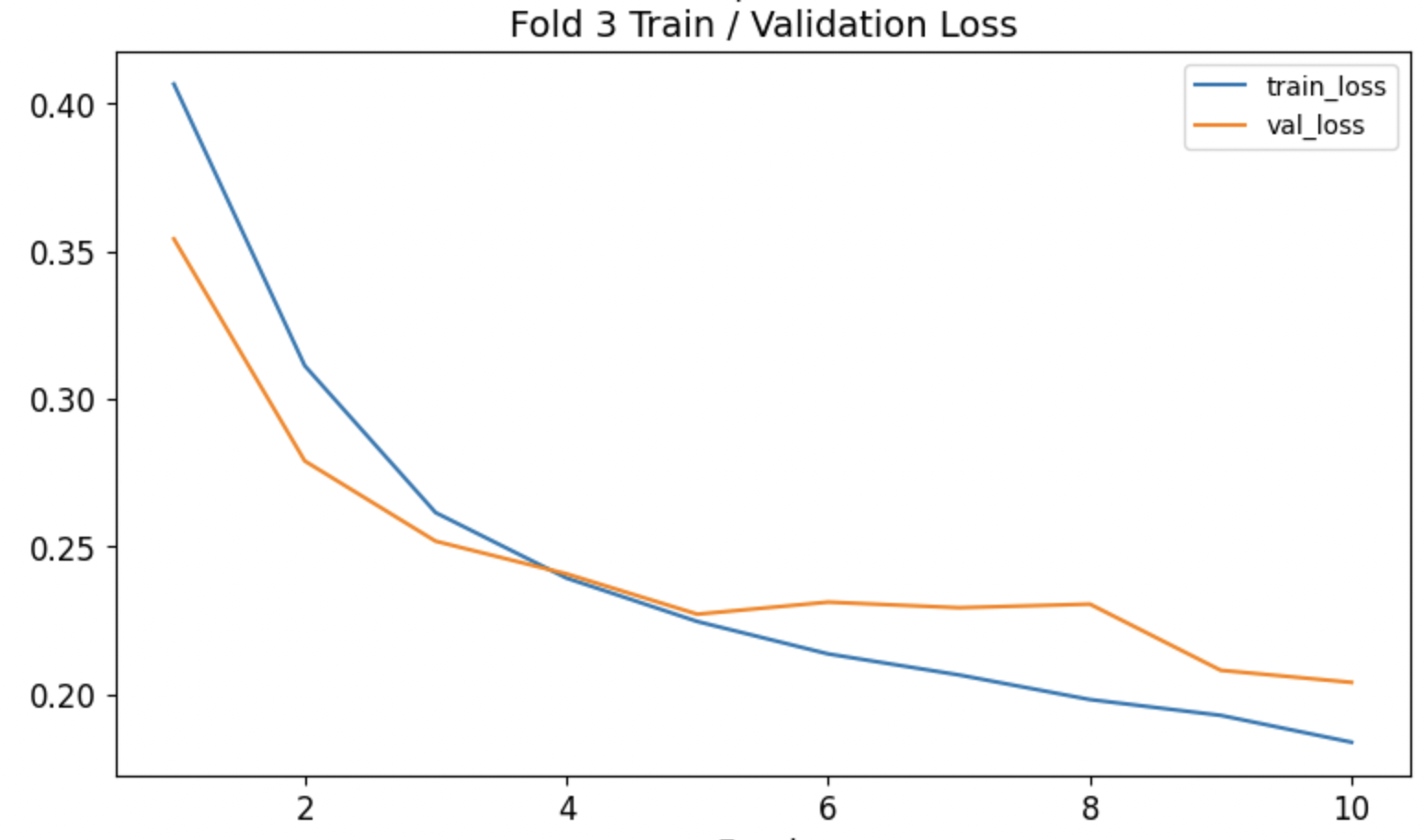}
\caption{BERT using Stratified K-Fold 3: The loss curve during the training}
\label{fig:fold3loss}
\end{figure}

BERT is a deep learning model that stands for Bidirectional Encoder Representations from Transformers. Each output unit of a transformer is attached to each input unit, and their correlation is automatically calculated based on their connection. K-fold is a cross-validation technique for calculating how well a machine learning model performs on new data. We maintained the ratio between the classes in each fold while using k fold cross valuation technique, where k is 4. We utilized the split procedure to obtain the train and test indexes for each split in order to generate the folds. The table \ref{tab:bert} shows performance evaluation of precision, recall, F-1 score of BERT using stratified k-fold. Furthermore, we can see that, in each fold our validation accuracy has increased significantly. In fold 0, the validation accuracy of the model was 92.80\% which increased to 93.93\% in the next fold. From fold 1 to 2 it became 93.93\% to 95.86\%. Finally, the validation accuracy increased to a maximum 98.45\% in fold 3. From figure \ref{fig:fold3metrics}, we can see the curve of validation accuracy, precision, recall and f1-score of fold 3. Moreover, figure \ref{fig:fold3loss} shows the loss curve of fold 3 during the training, which also states that BERT using stratified k-fold is the best performing model of our study.

\subsection{Confusion Matrix}
\begin{figure}[htbp]
\centering
\includegraphics[width=0.8\columnwidth]{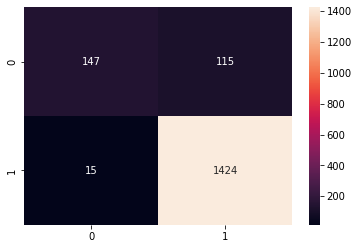}
\caption{Confusion Matrix}
\label{fig:cm}
\end{figure}

The confusion matrix is an important element in a machine learning model which determines the performance of the classification model. Accuracy, precision, responsiveness and recall values are all calculated using it. The divisions of true positive, false negative and true negative, false positive often take up the majority of the confusion matrix. Figure \ref{fig:cm} demonstrates the evaluation of the confusion matrix, which compares the actual target values to the predictions provided by our model to show how well the classification model performs.

\subsection{Local Interpretable Model-Agnostic Explanations}
\begin{figure}[htbp]
\centering
\includegraphics[width=\columnwidth]{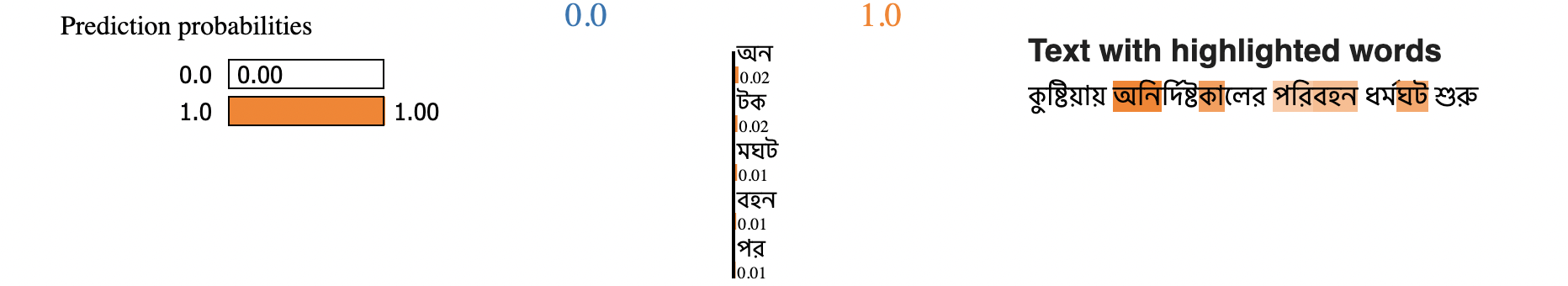}\\[4pt]
\includegraphics[width=\columnwidth]{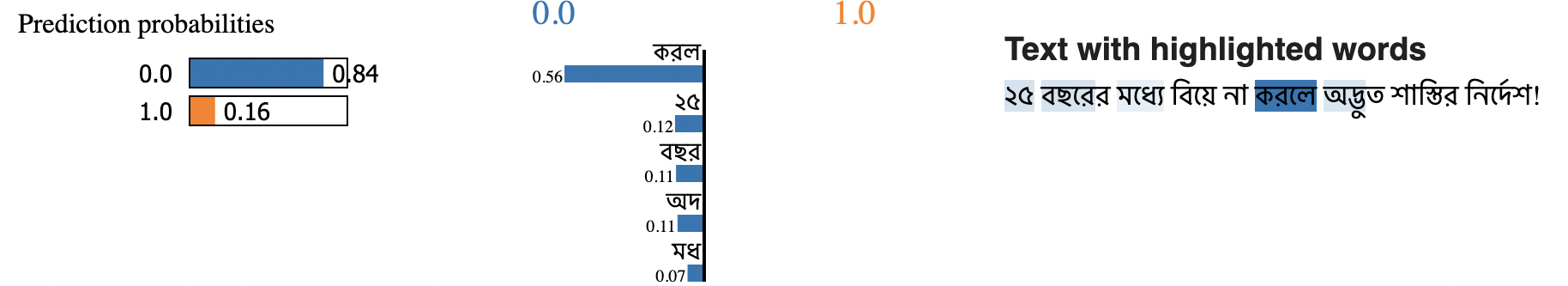}
\caption{LIME Prediction: Authentic News and Fake News. Here, Orange highlighted regions represent the Authentic News of a single word whereas Blue highlighted regions are represented as Fake News.}
\label{fig:lime}
\end{figure}

Local Interpretable Model-Agnostic Explanations (LIME) has been applied to add predictability to our data. Figure \ref{fig:lime} shows some inputs and their LIME predictions whether they are considering as authentic or Fake news. Here, orange highlighted regions represent authentic news of a single word, whereas blue highlighted regions are represented as fake news. In the first input of figure \ref{fig:lime}, LIME confidently determines it as authentic news with 100\% accuracy, and it emphasizes the key phrases so that users may see how LIME reached its conclusion. Next, the second input shows LIME predictions which demonstrate that the news is fake with an 84\% accuracy. With the prediction possibilities of each input LIME adds interpretability to our system.

\section{Conclusion}
There are numerous drawbacks to fake news, which can spread to a threatening level, if not addressed quickly using a system like ours, which can be utilized to mitigate the issues mentioned earlier to a greater extent. Therefore, building a model to detect fake news is crucial to protect the integrity of the media in a nation and save the society from the chaos of misleading information. We provided a comparison of Machine Learning models in this study to select the best fitting model, with Random Forest which attaining the maximum accuracy of 86.48 percent. Furthermore, we employed a BERT-based model with stratified K-Fold cross validation to detect Bangla fake news with 98.45 percent accuracy with the validation data. Additionally, we have added LIME, which adds interpretability to our system. BERT's pre-trained and fully linked layers are used in this research to collect deep properties and classify false news. In future work, we want to collect more relevant datasets and test out different algorithms. We also would like to use SHAP (Shapley Additive Explanations) explainable AI to interpret fake news and rumors.

\end{document}